\documentclass[letterpaper]{article} % DO NOT CHANGE THIS
\usepackage{aaai2027}  % DO NOT CHANGE THIS
\usepackage[hyphens]{url}  % DO NOT CHANGE THIS
\usepackage{graphicx} % DO NOT CHANGE THIS
\usepackage{amsmath,amssymb,bm}
\def\UrlFont{\rm}  % DO NOT CHANGE THIS
\usepackage{natbib}  % DO NOT CHANGE THIS AND DO NOT ADD ANY OPTIONS TO IT
\usepackage{caption} % DO NOT CHANGE THIS AND DO NOT ADD ANY OPTIONS TO IT
\usepackage{algorithm}
\usepackage{algorithmic}

\usepackage{newfloat}
\usepackage{listings}
\DeclareCaptionStyle{ruled}{labelfont=normalfont,labelsep=colon,strut=off} % DO NOT CHANGE THIS
\floatstyle{ruled}
\newfloat{listing}{tb}{lst}{}
\floatname{listing}{Listing}

\usepackage{booktabs}

\usepackage{multirow}
\usepackage{xcolor}
\usepackage{adjustbox}
\newcommand{\diff}[1]{\,{\scriptsize\textcolor{gray}{(#1)}}}

\title{LTD3: Long-Tailed Dataset Distillation with Diverse Experts}
\author {
    Junseok Kim,
    Chanyoung Ko,
    Jae Won Cho\corresponding
}
\affiliations {
    Konkuk University, South Korea\\
    \{junseokkim, cyko1218, chojw\}@konkuk.ac.kr
}

\begin{document}

\maketitle

\begin{abstract}
The task of dataset distillation (DD) compresses a large training set into a small synthetic set while retaining the essential information needed to train models.
Most DD methods, however, are developed for balanced class distributions and struggle on long-tailed datasets. 
Recent long-tailed DD methods attempt to address this issue within a decoupled DD framework by using a single debiased teacher. 
However, a single teacher suffers from a head--tail distillation trade-off where improving tail-class supervision can weaken the information transferred from head classes.
In this work, we propose \textit{Long-Tailed Dataset Distillation with Diverse Experts} (\textbf{LTD3}), a long-tailed DD framework that uses multiple experts to provide complementary supervision for head, medium, and tail classes. 
Our multi-expert teacher shares its early layers and branches into specialized expert pathways at later depths.
Distinct class-prior adjustments specialize the experts for different portions of the class distribution, while dedicated objectives encourage diversity in both their representations and predictions. 
During distillation, the feature statistics from the shared layers and all expert branches are matched, and the expert logits are aggregated to generate soft labels. 
Extensive experiments on long-tailed benchmarks show improvements over long-tailed DD baselines across a range of imbalance factors and synthetic-data budgets. 
At IF=10, our method improves top-1 accuracy over RLDD by 5.1\% on CIFAR-10-LT with IPC=10 and by 9.7\% on ImageNet-LT with IPC=20.
\end{abstract}

\begin{links}
    \link{Code}{https://github.com/koesnujmik/LTD3}
\end{links}

\section{Introduction}

\begin{figure}[t]
    \centering
    \includegraphics[width=.95\linewidth]{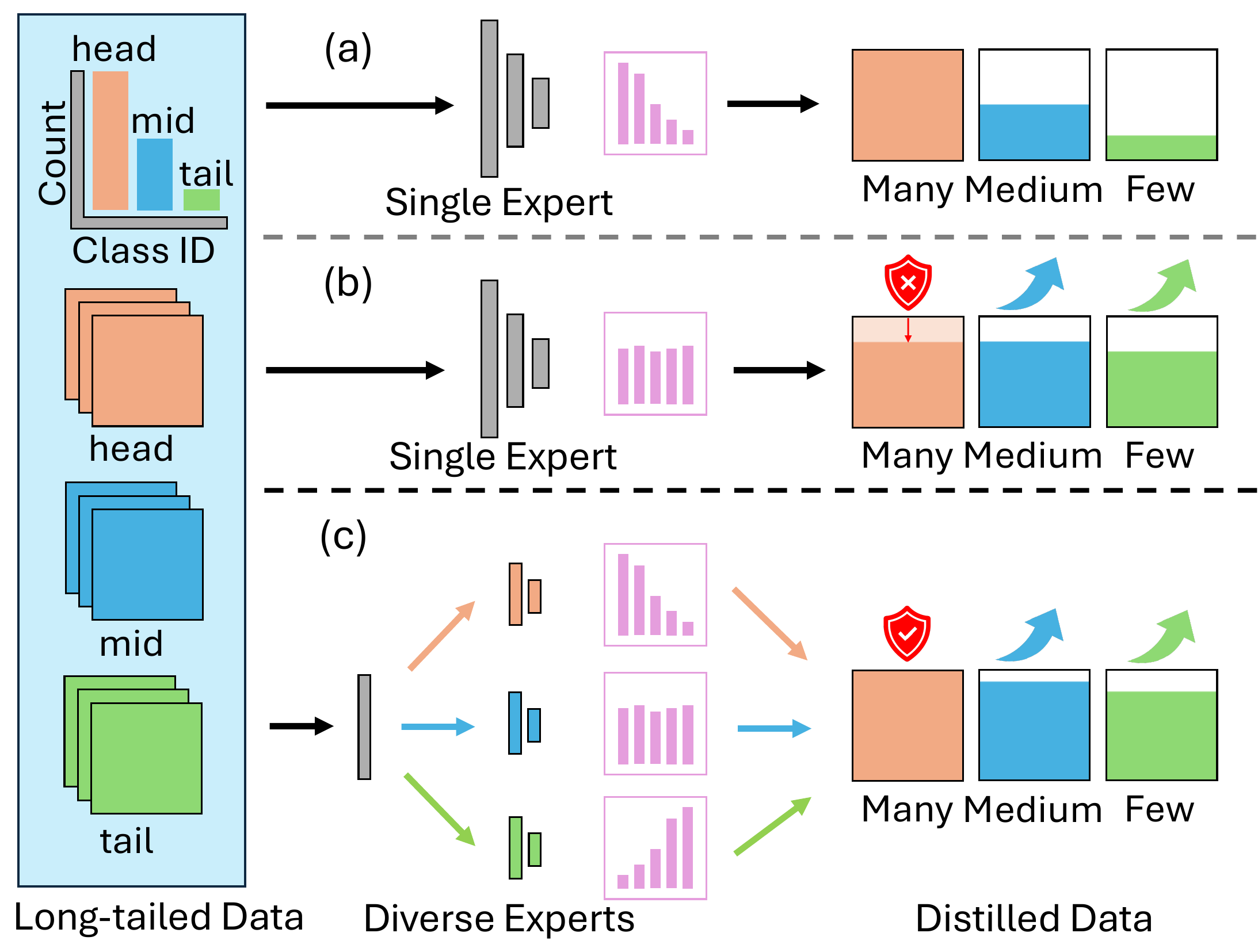}
    \small
    \caption{Comparison between single-expert and multiple expert supervision in LTDD.
    (a)~A biased single teacher primarily preserves information from head classes.
    (b)~A debiased single teacher improves knowledge transfer to tail classes at the expense of head-class information.
    (c)~Our diverse experts provide complementary supervision by specializing in different regions of the class-frequency distribution.}
    \label{fig:teaser}
\end{figure}

\begin{figure}[t]
    \centering
    \includegraphics[width=.95\linewidth]{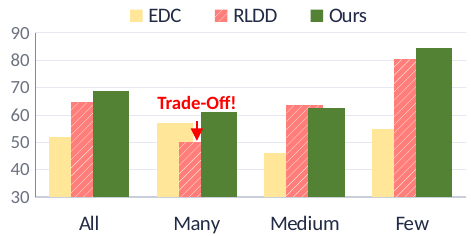}
    \small
    \caption{Student top-1 accuracy on CIFAR10-LT (IF = 10, IPC = 10). RLDD improves Medium- and Few-group accuracy over EDC at the cost of Many-group accuracy, whereas our method improves all three groups.
    }
    \label{fig:tradeoff}
\end{figure}

Modern visual recognition has advanced substantially through the use of large-scale training datasets, which have enabled deep models to achieve increasingly strong predictive performance~\cite{deng2009imagenet, sun2017revisiting,baek2026stay}.
However, training on such datasets requires substantial resources for data storage, transmission, annotation, and repeated model optimization.
Reducing the amount of training data can alleviate these costs, but simple data reduction may remove informative examples and weaken the supervision available for model learning~\cite{sener2017active, paul2021deep}.
The challenge is therefore not merely to use fewer samples, but to retain the learning value of the original dataset within a much smaller training set. 

Dataset distillation (DD) is a deep learning task that directly addresses this goal by synthesizing a compact training set that preserves the essential learning information of a much larger real dataset.
Models trained on the distilled data are expected to achieve performance comparable to those trained on the full dataset, while requiring substantially less storage and computation~\cite{wang2018dataset, yu2023dataset, liu2025evolution}.
Early DD methods jointly optimized synthetic data through repeated model training, which made them difficult to scale to large datasets~\cite{zhao2021dataset, cazenavette2022dataset, zhao2023dataset}.
More recent decoupled approaches separate model training from synthetic-data construction, enabling DD to operate at the scale of ImageNet~\cite{yin2023squeeze, sun2024diversity, shao2024elucidating}.
Despite this progress, existing methods have been developed and evaluated primarily on class-balanced datasets~\cite{lei2023comprehensive}.

Many real-world datasets, however, follow a long-tailed distribution, with abundant samples for a few head classes and only a few samples for many tail classes~\cite{zhang2023deep}. Long-Tailed Dataset Distillation (LTDD) seeks to construct a class-balanced synthetic set from such imbalanced data~\cite{zhao2025distilling}. Although assigning the same number of synthetic images to each class balances the data budget, it does not guarantee that equally useful information is preserved across classes. Prior LTDD methods have therefore aimed to mitigate head-class bias at different stages of the distillation process, including training trajectories~\cite{zhao2025distilling}, soft-label generation~\cite{jiang2025rectifying}, and feature-statistic estimation~\cite{cui2026rethinking}. Among these methods, RLDD~\cite{cui2026rethinking} is most closely related to our work, using a debiased expert both to guide synthetic-image construction through feature-statistic matching and to assign soft labels to the resulting images. However, because both stages rely on the same expert, the distilled dataset remains limited to the information captured by that expert. As conceptually illustrated in Fig.~\ref{fig:teaser}, a biased expert tends to preserve information from head classes, whereas debiasing improves the information transferred from middle and tail classes but may weaken that from head classes.

The empirical results in Fig.~\ref{fig:tradeoff} confirm this head--tail distillation trade-off in student performance. Compared with a biased expert, a debiased expert improves performance on middle and tail classes but reduces performance on head classes. We conjecture that this trade-off arises because the expert serves as the sole source of information for both components of the distilled dataset. Its intermediate feature statistics guide which visual patterns are encoded in the synthetic images, while its predictions determine the class relationships conveyed by their soft labels. Consequently, debiasing the expert affects both information pathways simultaneously by shifting its feature statistics and predictions toward underrepresented classes. This strengthens the information transferred from middle and tail classes but can weaken the information from head classes conveyed through both the synthetic images and their labels. These observations suggest that relying on a single expert may limit the ability of the distilled dataset to preserve useful information across the full class distribution.

To address this limitation, we introduce a partially shared multi-expert teacher for long-tailed dataset distillation.
The teacher consists of shared early layers followed by expert-specific later layers and classifiers.
Each expert is trained with a distinct class-prior adjustment to specialize in a different region of the class-frequency spectrum, while diversity objectives encourage differences in their representations and predictions.
Through this design, the shared layers capture common visual patterns, whereas the expert-specific components provide specialized signals with different strengths across the class distribution.
During synthetic-image construction, we match feature statistics from the shared layers and all expert branches, allowing the synthetic images to preserve a broader range of visual information.
For soft-label generation, we aggregate the expert predictions to transfer their collective knowledge to the distilled dataset.

Our main contributions are summarized as follows:
\begin{itemize}
    \item We identify a head--tail distillation trade-off in long-tailed dataset distillation. Our analysis shows that debiasing a single expert improves the transfer of tail-class information but can weaken useful information from head classes.

    \item We propose a partially shared multi-expert teacher model that we name \textit{Long-Tailed Dataset Distillation with Diverse Experts} (\textbf{LTD3}), whose distinct class-prior adjustments and diversity objectives enable its experts to develop specialized representations and predictions across the class distribution.

    \item We develop a multi-expert distillation framework that constructs synthetic images and soft labels to capture useful information across the class distribution.
    
    \item Extensive experiments across long-tailed benchmarks, imbalance factors, and synthetic-data budgets validate the individual components and demonstrate consistent improvements over strong LTDD baselines.
\end{itemize}
\section{Related Work}

\subsection{Dataset Distillation}

Dataset distillation (DD) aims to condense the knowledge of a large real dataset into a substantially smaller synthetic dataset that can effectively train downstream models. Based on the information used to optimize the synthetic data, existing DD methods can be broadly categorized into gradient matching~\cite{zhao2021dataset,lee2022dataset}, trajectory matching~\cite{cazenavette2022dataset}, and distribution matching~\cite{zhao2023dataset,zhao2023improved}. These methods often require substantial computation or memory, limiting their scalability to large datasets. Recent generative~\cite{cazenavette2023generalizing,gu2024efficient} and decoupled DD approaches~\cite{yin2023squeeze, sun2024diversity,shao2024elucidating} seek to reduce this burden through more scalable synthetic-data construction. In particular, decoupled DD follows a three-stage squeeze--recover--relabel pipeline, training a teacher on the real dataset, constructing synthetic images under its guidance, and assigning soft labels using its predictions.

Recent studies extend DD to long-tailed distributions. DAMED~\cite{zhao2025distilling} mitigates biased trajectory supervision through distribution-agnostic matching and expert decoupling, but retains the computational burden associated with trajectory-based distillation. ADSA~\cite{jiang2025rectifying} identifies biases embedded in soft labels and introduces an adaptive alignment mechanism for post-hoc calibration, focusing primarily on label correction rather than synthetic-image recovery. RLDD~\cite{cui2026rethinking} adopts a decoupled DD framework that improves synthetic-image recovery through debiased feature-statistic alignment and refines the supervision used for soft relabeling. Despite this progress, existing LTDD methods have yet to fully exploit knowledge from multiple experts with different strengths across the class distribution. To bridge this gap, we introduce a multi-expert teacher for decoupled LTDD that uses expert-specific statistics during synthetic-image recovery and aggregated expert predictions during soft relabeling.

\subsection{Long-Tailed Recognition}

Long-tailed recognition aims to learn models that perform well across classes despite highly skewed training distributions, under which standard training tends to produce predictions biased toward head classes~\cite{zhang2023deep}. Existing approaches address this problem from several perspectives. Data-level methods modify the training distribution through re-sampling~\cite{shi2023re}, while feature-level methods enhance tail-class representations~\cite{chu2020feature,kim2020m2m}. Loss-based methods balance class contributions or correct decision boundaries using class-frequency information~\cite{cui2019class,ren2020balanced,menon2021longtail}. Decoupled approaches instead separate representation learning from classifier training, allowing the feature extractor and classifier to be optimized under different class distributions~\cite{kang2019decoupling}. These methods primarily improve long-tailed recognition by modifying the data distribution, training objective, or classifier of a single model.

Multi-branch and multi-expert architectures are complementary. 
BBN~\cite{zhou2020bbn} employs a conventional branch and a re-balanced branch, gradually adjusting their contributions through cumulative learning. RIDE~\cite{wang2021longtailed} promotes diversity among distribution-aware experts and dynamically routes samples according to their difficulty. BalPoE~\cite{aimar2023balanced} trains calibrated experts with different target class distributions and combines their predictions for balanced recognition. GUIDE~\cite{dong2026guide} promotes expert specialization through competitive learning and uses uncertainty-aware gating to adaptively combine expert knowledge. These methods use multiple experts to improve predictions on the original long-tailed dataset. Motivated by these advances, we introduce a multi-expert teacher for long-tailed dataset distillation.
\section{Methodology}
\begin{figure*}[ht]
    \centering
    \includegraphics[width=1\textwidth]{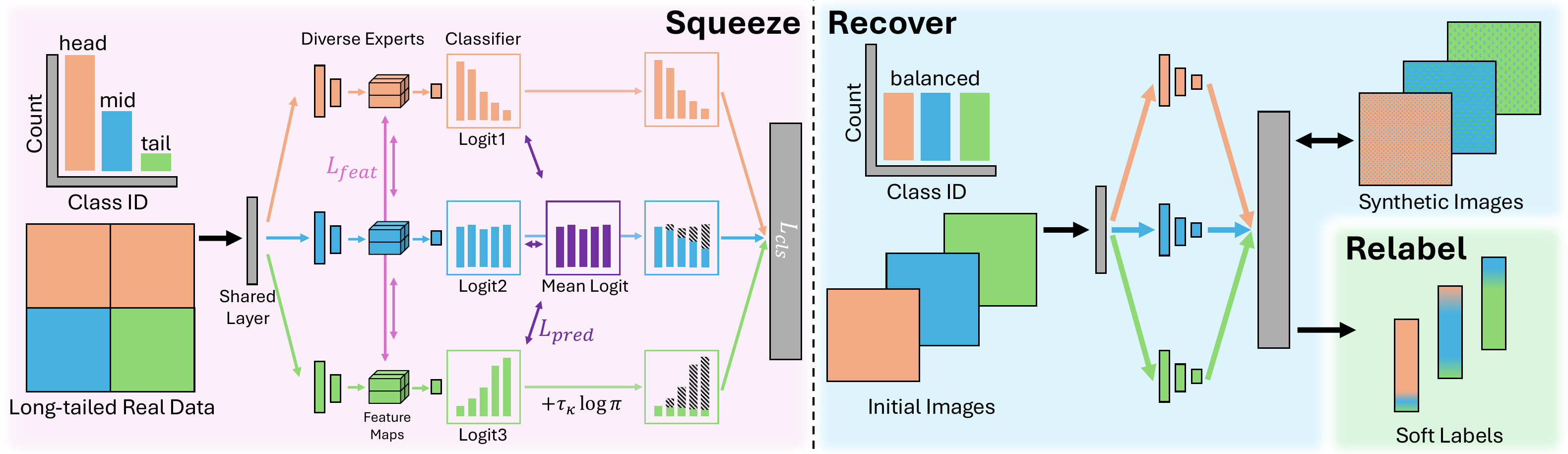}
    \caption{Overview of our framework.
    In Squeeze, a partially shared multi-expert teacher is trained on long-tailed real data, where experts specialize in different class-frequency regions through distinct class-prior adjustments and diversity regularization. In Recover, class-balanced initial images are optimized using classification guidance and multi-expert statistics matching. In Relabel, the recovered synthetic images are assigned soft labels by aggregating the expert logits.}
    \label{fig:pipeline}
\end{figure*}

\subsection{Problem Formulation}
We consider a long-tailed training set $\mathcal{D}=\{(x_i,y_i)\}_{i=1}^{|\mathcal{D}|}$ over $C$ classes, where $y_i\in\{0,\ldots,C{-}1\}$. In this setting, head classes contain abundant samples, whereas tail classes are represented by progressively fewer samples. Let $\mathcal{D}_c=\{(x_i,y_i)\in\mathcal{D}\mid y_i=c\}$ denote the samples of class $c$, and let $n_c=|\mathcal{D}_c|$. We index the classes in decreasing order of size, such that $n_0\geq n_1\geq\cdots\geq n_{C-1}$.

Our goal is to construct a compact, class-balanced synthetic set $\mathcal{S}=\{(\hat{x}_i,\hat{y}_i,\tilde{y}_i)\}_{i=1}^{|\mathcal{S}|}$ with $|\mathcal{S}|\ll|\mathcal{D}|$, where $\hat{y}_i$ is a one-hot hard label and $\tilde{y}_i$ is a soft logit vector for $\hat{x}_i$. Let $\mathcal{S}_c$ denote the synthetic samples of class $c$. Every class receives the same budget of $|\mathcal{S}_c|=\mathrm{IPC}$ for all $c$.

Let $f_\theta$ denote a model with parameters $\theta$. Given
$\mathcal{S}$, the student parameters are obtained by
\begin{equation}
    \theta_{\mathcal{S}}
    = \arg\min_{\theta}\;
    \mathbb{E}_{(\hat{x},\hat{y},\tilde{y})\sim\mathcal{S}}
    \left[
        \ell_{\mathrm{train}}
        \bigl(f_\theta(\hat{x}),\hat{y},\tilde{y}\bigr)
    \right].
    \label{eq:student_training}
\end{equation}
Let $\mathcal{T}$ denote a class-balanced test set. The ideal distillation
objective is:
\begin{equation}
    \mathcal{S}^{\star}
    = \arg\min_{\mathcal{S}}\;
    \mathbb{E}_{(x,y)\sim\mathcal{T}}
    \left[
        \ell_{\mathrm{eval}}
        \bigl(f_{\theta_{\mathcal{S}}}(x),y\bigr)
    \right].
    \label{eq:distillation_objective}
\end{equation}

\subsection{Method Overview}
Our method follows a decoupled dataset distillation framework consisting of
Squeeze, Recover, and Relabel stages. In the Squeeze stage, we train a
multi-expert teacher, a partially shared network that branches into
expert-specific pathways and classifiers. Each expert is optimized with a
distinct class-prior adjustment. We
further encourage complementary feature representations and predictive
distributions across experts during teacher training.

Following RDED~\cite{sun2024diversity}, we initialize the synthetic images
from real image patches selected by teacher loss. During Recover, we freeze the
teacher and optimize the synthetic images using both classification guidance
and statistics matching over the shared and expert-specific layers.

Finally, in the Relabel stage, we aggregate the expert logits to generate soft labels, 
and train the student on the recovered images with both the soft and hard labels.
We next describe the multi-expert teacher and statistics matching in detail.

\subsection{Diverse Multi-Expert Teacher}

We construct a teacher with $K$ experts by splitting a single backbone at an
intermediate depth. The layers before the split form a shared base
$g_{\mathrm{b}}$, and each expert $k$ has its own instance of the remaining
layers, $g_k$, together with a classification head $q_k$. For an input $x$, 
expert $k$ computes
\begin{equation}
    h_k = g_k\bigl(g_{\mathrm{b}}(x)\bigr),
    \quad
    z_k = q_k(h_k),
    \quad
    k=1,\ldots,K,
    \label{eq:multi_expert_architecture}
\end{equation}
where $h_k$ is the expert feature and $z_k\in\mathbb{R}^{C}$ denotes the expert
logits. We branch at an intermediate layer rather than duplicating only the
classification heads because the Recover stage optimizes the synthetic images
against feature statistics. Separating the experts from the
feature-extraction stage onward lets each expert form its own feature
distribution and provide a specialized matching signal. The teacher
prediction averages the raw expert logits,
\begin{equation}
    \bar{z}(x)=\frac{1}{K}\sum_{k=1}^{K}z_k(x).
    \label{eq:expert_logit_average}
\end{equation}
We train the teacher with class-prior-adjusted classification and expert
diversity objectives established in long-tailed
recognition~\cite{wang2021longtailed,aimar2023balanced,dong2026guide}.
To specialize the branches for the distribution of long-tailed data, each expert is trained under its own class-prior adjustment of strength $\tau_k$:
\begin{equation}
    \mathcal{L}_{\mathrm{cls}}
    =\frac{1}{K}\sum_{k=1}^{K}
    \mathbb{E}_{(x,y)\sim\mathcal{D}}
    \left[\ell_{\mathrm{ce}}\bigl(z_k(x)+\tau_k\log\pi,\;y\bigr)\right],
    \label{eq:expert_classification_loss}
\end{equation}
where $\ell_{\mathrm{ce}}$ is the cross-entropy loss,
$\pi_c=n_c/|\mathcal{D}|$ is the empirical class prior, and
$\log\pi=(\log\pi_0,\ldots,\log\pi_{C-1})$ is added element-wise. The
strength $\tau_k$ determines the class distribution toward which expert $k$
is optimized. With $\tau_k=0$ the expert minimizes the standard
cross-entropy and follows the long-tailed training distribution, favoring
head classes, while larger $\tau_k$ compensates the class prior more
strongly and shifts the expert toward tail classes. The experts thus
specialize in complementary portions of the class-frequency spectrum while
sharing supervision from the same long-tailed training set.

Adjusting the class prior alone does not guarantee complementary experts.
An ensemble of identical experts collapses to a single model, and its
advantage over the individual experts grows with the disagreement among
them. We therefore diversify the experts at both the
representation and the prediction level.
At the feature level, we minimize the average cosine similarity across all $\binom{K}{2}$ unique pairs of expert features,
\begin{equation}
    \mathcal{L}_{\mathrm{feat}}
    =\mathbb{E}_{x\sim\mathcal{D}}
    \left[
        \frac{2}{K(K-1)}
        \sum_{k=1}^{K-1}
        \sum_{j=k+1}^{K}
        \frac{h_k^{\top}h_j}
        {\|h_k\|_2\|h_j\|_2}
    \right].
    \label{eq:expert_feature_loss}
\end{equation}
This encourages each branch to learn a representation distinct from the others.
For prediction diversity, let
$p_k=\operatorname{softmax}(z_k/T_{\mathrm{div}})$ and
$\bar{p}=\frac{1}{K}\sum_{k}p_k$. We measure prediction diversity by the
average divergence between each expert distribution and the ensemble
distribution,
\begin{equation}
    \mathcal{L}_{\mathrm{pred}}
    =\mathbb{E}_{x\sim\mathcal{D}}
    \left[
        \frac{1}{K}\sum_{k=1}^{K}
        D_{\mathrm{KL}}\bigl(p_k\,\|\,\bar{p}\bigr)
    \right].
    \label{eq:expert_prediction_loss}
\end{equation}
Combining the three terms gives the teacher objective:
\begin{equation}
    \mathcal{L}_{\mathrm{teacher}}
    =\mathcal{L}_{\mathrm{cls}}
    +\lambda_{\mathrm{feat}}\mathcal{L}_{\mathrm{feat}}
    -\lambda_{\mathrm{pred}}\mathcal{L}_{\mathrm{pred}}.
    \label{eq:multi_expert_teacher_loss}
\end{equation}
Minimizing $\mathcal{L}_{\mathrm{feat}}$ separates the expert representations,
while the negative coefficient on $\mathcal{L}_{\mathrm{pred}}$ promotes
prediction diversity. The classification term anchors each expert to the
ground-truth supervision.

\begin{table*}[ht!]
\centering
\resizebox{1\textwidth}{!}{%
\begin{tabular}{lcccccccccccccc}
\toprule
Dataset & \multicolumn{6}{c}{\textbf{CIFAR-10-LT}} & \multicolumn{4}{c}{\textbf{CIFAR-100-LT}} & \multicolumn{4}{c}{\textbf{ImageNet-LT}} \\
\cmidrule(lr){2-7}\cmidrule(lr){8-11}\cmidrule(lr){12-15}
IF & \multicolumn{2}{c}{10} & \multicolumn{2}{c}{50} & \multicolumn{2}{c}{100} & \multicolumn{2}{c}{10} & \multicolumn{2}{c}{50} & \multicolumn{2}{c}{5} & \multicolumn{2}{c}{10} \\
\cmidrule(lr){2-3}\cmidrule(lr){4-5}\cmidrule(lr){6-7}\cmidrule(lr){8-9}\cmidrule(lr){10-11}\cmidrule(lr){12-13}\cmidrule(lr){14-15}
IPC & 10 & 50 & 10 & 50 & 10 & 50 & 10 & 50 & 10 & 50 & 10 & 20 & 10 & 20 \\
\midrule
EDC   & $56.4$ & $68.5$ & $55.2$ & $64.1$ & $53.2$ & $60.5$ & $31.5$ & $38.5$ & $30.2$ & -- & -- & -- & -- & -- \\
DAMED & $58.1$ & $70.5$ & $54.2$ & $65.8$ & $53.4$ & $64.0$ & $31.5$ & $40.0$ & $29.8$ & $33.2$ & $20.8$ & $21.0$ & $20.3$ & $20.7$ \\
RLDD  & $63.6$ & $74.1$ & $62.9$ & $70.6$ & $62.7$ & $68.8$ & $47.1$ & $49.9$ & $42.1$ & $\mathbf{44.2}$ & $24.7$ & $25.0$ & $23.5$ & $24.1$ \\
\textbf{Ours} & $\mathbf{68.7}$ & $\mathbf{78.8}$ & $\mathbf{67.3}$ & $\mathbf{75.3}$ & $\mathbf{65.9}$ & $\mathbf{72.2}$ & $\mathbf{48.9}$ & $\mathbf{50.6}$ & $\mathbf{43.0}$ & $43.7$ & $\mathbf{31.8}$ & $\mathbf{34.6}$ & $\mathbf{31.5}$ & $\mathbf{33.8}$ \\
\bottomrule
\end{tabular}%
}
\caption{Top-1 test accuracy (\%) of our method compared to previous dataset distillation methods under various IF and IPC settings on various long-tailed datasets CIFAR-10-LT, CIFAR-100-LT, and ImageNet-LT. The best results are shown in bold.}
\label{tab:main}
\end{table*}

\subsection{Multi-Expert Statistics Matching}

During the Recover stage, we freeze the multi-expert teacher and optimize the synthetic
images by aligning their statistics with those of the real data. Let
$\mathcal{I}_{\mathrm{b}}$ and $\mathcal{I}_k$ denote the indices of the layers
in $g_{\mathrm{b}}$ and $g_k$, respectively, at which statistics are matched.
For each layer $l$, we write the discrepancy between the real and synthetic
statistics as:
\begin{equation}
    \begin{aligned}
        \mathcal{R}_l(\mathcal{S},\mathcal{D})
        ={}&\left\|\boldsymbol{\mu}_l(\mathcal{S})
        -\boldsymbol{\mu}_l(\mathcal{D})\right\|_2 \\
        &+\left\|\boldsymbol{\sigma}_l^2(\mathcal{S})
        -\boldsymbol{\sigma}_l^2(\mathcal{D})\right\|_2.
    \end{aligned}
    \label{eq:layer_statistics_discrepancy}
\end{equation}
Here, $\boldsymbol{\mu}_l(\mathcal{X})$ and
$\boldsymbol{\sigma}_l^2(\mathcal{X})$ denote the mean and variance computed at
layer $l$ for dataset $\mathcal{X}$.

We match these statistics at both the shared layers and every expert-specific
branch:
\begin{equation}
    \mathcal{L}_{\mathrm{stat}}^{\mathrm{ME}}(\mathcal{S},\mathcal{D})
    = \sum_{l\in\mathcal{I}_{\mathrm{b}}}
        \mathcal{R}_l(\mathcal{S},\mathcal{D})
    + \sum_{k=1}^{K}\sum_{l\in\mathcal{I}_k}
        \mathcal{R}_l(\mathcal{S},\mathcal{D}).
    \label{eq:multi_expert_statistics_matching}
\end{equation}
The shared-layer statistics are matched once, whereas the statistics after the
branching point are matched separately for each expert. A single forward pass
evaluates the shared path and all expert branches, providing all matching
signals jointly.

Matching statistics from a single teacher supervises the synthetic images
from only one perspective, tied to a particular trade-off between head and
tail classes. In contrast, the expert branches are specialized to
different portions of the class-frequency spectrum and trained to be
mutually diverse, so their statistics form complementary matching targets.
Jointly satisfying them lets the synthetic images preserve features
relevant across the entire class distribution.

\subsection{Ensemble Relabeling and Student Training}

After generating synthetic images from the Recover stage, we use the multi-expert teacher to assign soft labels to the generated images.
Since each expert is specialized to a different portion of the class-frequency spectrum, aggregating their logits yields soft labels that are informative for head and tail classes alike, delivering the experts' complementary knowledge to the student.
Let $a\sim\mathcal{A}$ denote a sampled augmentation and $\hat{x}^{a}=a(\hat{x})$ the augmented synthetic image.
We assign $\tilde{y}^{a}=\bar{z}(\hat{x}^{a})$ with the ensemble logits of Eq.~\eqref{eq:expert_logit_average}, store the augmentation parameters together with the soft label, and reuse the same transformation during student training.

The student is trained using both the ensemble soft label and the hard label
of each synthetic image. Specifically, the generic training objective in
Eq.~\eqref{eq:student_training} is listed as:
\begin{equation}
    \begin{aligned}
    \theta_{\mathcal{S}}
    = \arg\min_{\theta}\;
    \mathbb{E}_{\substack{(\hat{x},\hat{y})\sim\mathcal{S}\\
                          a\sim\mathcal{A}}}
    \Bigl[&
    \ell_{\mathrm{mse}}\!\left(
        f_\theta(\hat{x}^{a}),\tilde{y}^{a}
    \right) \\
    &+\lambda_{\mathrm{ce}}\,
    \ell_{\mathrm{ce}}\!\left(f_\theta(\hat{x}^{a}),\hat{y}\right)
    \Bigr],
    \end{aligned}
    \label{eq:student_hard_soft_objective}
\end{equation}
where $\ell_{\mathrm{mse}}$ denotes the mean squared error and
$\lambda_{\mathrm{ce}}$ controls the contribution of the cross-entropy loss.
Since the soft target is an unnormalized ensemble logit rather than a class
probability, the first term regresses the student logits directly onto the
teacher ensemble.

\section{Experiments}

\subsection{Experimental Settings}

\paragraph{Datasets}
To evaluate our method across datasets with different image resolutions and numbers of classes, we conduct experiments on three long-tailed benchmarks: CIFAR-10-LT, CIFAR-100-LT~\cite{cui2019class} 
% Tiny-ImageNet-LT~\cite{tiny-imagenet}, 
and ImageNet-LT~\cite{liu2019largeimagenetlt}. Following prior work, we construct the long-tailed variants by exponentially decreasing the number of training samples across classes. Specifically, the number of samples for class $c$ is determined by $|\mathcal{D}_c| = |\mathcal{D}_0| \phi^c$, where $\phi^c = \beta^{-(c/(C-1))}$, with $\beta$ denoting the imbalance factor (IF). A larger $\beta$ therefore indicates a more severe class imbalance. We evaluate our method under multiple imbalance factors and images-per-class (IPC) budgets to cover a range of long-tailed distillation settings.

\paragraph{Implementation Details} 
Following the multi-expert teacher described in the previous section, we implement the teacher using ConvNets~\cite{lecun1998gradient} with $K=3$ experts and a shared depth of 1. The expert-specific strength parameters are set to $\boldsymbol{\tau}=(0,1,2)$. We set the train loss weights to $\lambda_{\mathrm{feat}}=0.1$ and $\lambda_{\mathrm{pred}}=0.1$, respectively. 
Following prior work~\cite{cui2026rethinking}, we employ a depth-3 ConvNet as the student model for CIFAR-10-LT and CIFAR-100-LT, and a depth-4 ConvNet for ImageNet-LT.
During recover, when batch-normalization statistics are unavailable, we use the outputs of the convolutional layers for statistical matching. All experiments were repeated three times for fairness, and conducted primarily on a single NVIDIA RTX PRO 4000 GPU.

\subsection{Main Results and Discussions}

% \paragraph{Main Results.} 
As our primary goal is to evaluate Long-Tailed Dataset Distillation (LTDD), we compare the overall quality of our method against three strong baselines: EDC~\cite{shao2024elucidating}, DAMED~\cite{zhao2025distilling}, and RLDD~\cite{cui2026rethinking}. We consider diverse dataset scales, imbalance factors, and IPC budgets, as shown in Table~\ref{tab:main}.

Our method achieves the highest accuracy in 13 of the 14 evaluated settings. On CIFAR-10-LT, it consistently outperforms RLDD by between 3.2\% and 5.1\% across all imbalance factors and IPC budgets. Similar improvements are observed on CIFAR-100-LT, where our method obtains the best performance in all but one setting. The improvements are particularly substantial on ImageNet-LT, where our method exceeds RLDD by 7.1\% to 9.7\% across different imbalance factors and IPC budgets.
These results demonstrate that our method remains effective across varying dataset scales, imbalance severities, and synthetic-data budgets. The consistent gains support our motivation that combining expert-specific feature statistics for image recovery with aggregated expert predictions for soft relabeling provides richer distillation supervision than relying on a single expert.

\begin{table}[t]
\centering
\scriptsize
\renewcommand{\arraystretch}{1}

\begin{adjustbox}{max width=\columnwidth}
\begin{tabular}{@{\hspace{2pt}}clcccc@{\hspace{3pt}}}
\toprule
\textbf{IF, IPC} & \textbf{Method}
& \textbf{All} & \textbf{Many} & \textbf{Med.} & \textbf{Few} \\
\midrule

\multirow{3}{*}{10, 10}
& EDC*
& 52.0 & 57.0 & 46.2 & 54.8 \\

& RLDD*
& 64.6\diff{+12.6}
& 50.3\diff{-6.7}
& \textbf{63.5}\diff{+17.3}
& 80.3\diff{+25.5} \\

& \textbf{Ours}
& \textbf{68.7}\diff{+16.7}
& \textbf{61.1}\diff{+4.1}
& 62.6\diff{+16.4}
& \textbf{84.5}\diff{+29.7} \\

\cmidrule(lr){1-6}

\multirow{3}{*}{10, 50}
& EDC*
& 68.4 & \textbf{80.5} & 62.8 & 63.8 \\

& RLDD*
& 75.5\diff{+7.1}
& 69.8\diff{-10.7}
& 71.7\diff{+8.9}
& 86.1\diff{+22.3} \\

& \textbf{Ours}
& \textbf{78.8}\diff{+10.4}
& 77.1\diff{-3.4}
& \textbf{73.4}\diff{+10.6}
& \textbf{87.7}\diff{+23.9} \\

\midrule

\multirow{3}{*}{50, 10}
& EDC*
& 49.9 & \textbf{62.0} & 45.0 & 44.2 \\

& RLDD*
& 64.0\diff{+14.1}
& 57.0\diff{-5.0}
& 61.7\diff{+16.7}
& 74.0\diff{+29.8} \\

& \textbf{Ours}
& \textbf{67.3}\diff{+17.4}
& 59.0\diff{-3.0}
& \textbf{64.3}\diff{+19.3}
& \textbf{79.5}\diff{+35.3} \\

\cmidrule(lr){1-6}

\multirow{3}{*}{50, 50}
& EDC*
& 61.3 & \textbf{81.9} & 56.8 & 46.8 \\

& RLDD*
& 72.6\diff{+11.3}
& 71.1\diff{-10.8}
& 68.2\diff{+11.4}
& 79.9\diff{+33.1} \\

& \textbf{Ours}
& \textbf{75.3}\diff{+14.0}
& 73.9\diff{-8.0}
& \textbf{71.5}\diff{+14.7}
& \textbf{81.7}\diff{+34.9} \\

\midrule

\multirow{3}{*}{100, 10}
& EDC*
& 47.8 & \textbf{68.9} & 42.9 & 33.3 \\

& RLDD*
& 62.5\diff{+14.7}
& 58.7\diff{-10.2}
& 60.4\diff{+17.5}
& 68.9\diff{+35.6} \\

& \textbf{Ours}
& \textbf{65.9}\diff{+18.1}
& 58.9\diff{-10.0}
& \textbf{63.0}\diff{+20.1}
& \textbf{77.0}\diff{+43.7} \\

\cmidrule(lr){1-6}

\multirow{3}{*}{100, 50}
& EDC*
& 56.8 & \textbf{81.8} & 52.8 & 36.9 \\

& RLDD*
& 70.1\diff{+13.3}
& 72.6\diff{-9.2}
& 66.0\diff{+13.2}
& 72.9\diff{+36.0} \\

& \textbf{Ours}
& \textbf{72.2}\diff{+15.4}
& 73.5\diff{-8.3}
& \textbf{68.5}\diff{+15.7}
& \textbf{75.9}\diff{+39.0} \\

\bottomrule
\end{tabular}
\end{adjustbox}

\caption{Group-wise Top-1 accuracy (\%) on CIFAR-10-LT under
varying IFs and IPC budgets.
Gray values in parentheses denote performance difference from EDC*.
The best results are shown in bold.
* denotes models that we run on our machines using publicly available code.}
\label{tab:groupwise}
\end{table}

% \paragraph{Group-wise Performance}
In the setting of LTDD, overall accuracy alone might not reveal how performance gains are distributed across the class-frequency spectrum. We therefore further decompose our table and show per-group performance on various IF and IPC settings. 
% our main hypothesis that debiasing a single teacher improves medium- and few-shot performance at the cost of many-shot performance, whereas multi-expert supervision can mitigate this trade-off. Following prior work, we order the classes by training frequency, divide them into Many, Medium, and Few groups, and report the Top-1 accuracy of each group.
Following prior work, we order the classes by training frequency, dividing them into Many, Medium, and Few groups and report the Top-1 accuracy of each group. 
As shown in Table~\ref{tab:groupwise}, RLDD* substantially improves the Medium and Few groups over EDC* but consistently reduces accuracy on the Many group. This pattern is observed across all evaluated imbalance factors and IPC budgets, demonstrating the head--tail trade-off associated with its debiased supervision. Compared with RLDD*, our method achieves higher overall, Many-group, and Few-group accuracy in all six settings, while improving Medium-group accuracy in five of the six settings. Although it does not fully recover the EDC* Many-group accuracy in every setting, it consistently reduces the degradation while retaining strong gains for underrepresented classes. These results support the hypothesis that debiasing a single teacher improves medium- and few-shot performance at the cost of many-shot performance, whereas multi-expert supervision can mitigate this trade-off. 
% the effectiveness of combining supervision from multiple specialized experts to mitigate the head--tail trade-off in long-tailed dataset distillation.

\subsection{Ablation Experiments}

We conduct comprehensive ablations to examine the contribution of each component and validate our key design choices. Unless otherwise specified, all experiments are conducted on CIFAR-10-LT at $\mathrm{IF}=50$ and $\mathrm{IPC}=10$.

\paragraph{Component Ablation}
% Our method transfers multi-expert knowledge through two stages of the decoupled pipeline: multi-expert statistics matching guides synthetic-image recovery, while ensemble-logit relabeling provides soft-label supervision. To isolate their respective contributions, we begin with a single debiased teacher of RLDD for both stages and independently enable the multi-expert component in Recover and Relabel.

As our method have two main components, multi-expert statistics matching and ensemble relabeling, we ablate each components to test each of its effects and show our results in Table~\ref{tab:component_ablation}.
We find that multi-expert recovery alone improves overall accuracy and performance across all three frequency groups over the single-teacher baseline. In contrast, ensemble relabeling alone improves the Medium and Few groups but substantially reduces Many-group accuracy, indicating that label debiasing favors underrepresented classes at the expense of head classes. Combining the two components achieves the best overall and Few-group accuracy while maintaining strong performance on the Many and Medium groups. These results indicate that the two stages play complementary roles: multi-expert recovery helps preserve information from frequent classes, whereas ensemble relabeling strengthens supervision for underrepresented classes. Their combination therefore provides a better balance across the class-frequency spectrum.

\begin{table}[t]
\centering
\small
\setlength{\tabcolsep}{5pt}
\begin{tabular}{cccccc}
\toprule
ME Recover & Ens. Relabel & All & Many & Medium & Few \\
\midrule
--         & --           & 64.0 & 57.0 & 61.7 & 74.0 \\
\checkmark & --           & 66.4 & \textbf{61.5} & 62.7 & 76.2 \\
--         & \checkmark   & 61.6 & 39.7 & \textbf{65.5} & 78.3 \\
\checkmark & \checkmark   & \textbf{67.3} & 59.0 & 64.3 & \textbf{79.5} \\
\bottomrule
\end{tabular}
\caption{Component Ablation on CIFAR-10-LT
(IF = 50, IPC = 10). ME Recover denotes
statistics matching over all expert branches. Ens.\ Relabel denotes
soft-label generation using ensemble logits. When a component is disabled,
its single-teacher counterpart is used. The best results are shown in bold.}
\label{tab:component_ablation}
\end{table}

\begin{table}[t]
\centering
\setlength{\tabcolsep}{2pt} % 필요시 주석 해제하여 열 간격 조절
\begin{tabular}{lcccc}
\toprule
Teacher Loss & All & Many & Medium & Few \\
\midrule
w/o Diverse $\tau$               & $58.7$ & $\textbf{82.6}$ & $56.9$ & $37.3$ \\
w/o $\mathcal{L}_{\mathrm{feat}}$ & $66.3$ & $57.5$ & $62.8$ & $79.6$ \\
w/o $\mathcal{L}_{\mathrm{pred}}$ & $66.3$ & $56.8$ & $62.8$ & $\textbf{80.3}$ \\
Full (ours)                       & $\textbf{67.3}$ & $59.0$ & $\textbf{64.3}$ & $79.5$ \\
\bottomrule
\end{tabular}
\caption{Ablation of the Teacher Loss on CIFAR-10-LT ($\mathrm{IF}=50$, $\mathrm{IPC}=10$). The best results are shown in bold.}
\label{tab:diversity_ablation}
\end{table}

\paragraph{Teacher Loss Ablation}
% To assess whether the proposed teacher objective produces useful expert specialization, 
We further ablate the three proposed loss components in Eqs.~\ref{eq:expert_classification_loss}--\ref{eq:expert_prediction_loss}.
% heterogeneous prior adjustments in $\mathcal{L}_{\mathrm{cls}}$, feature diversity regularization $\mathcal{L}_{\mathrm{feat}}$, and prediction diversity regularization $\mathcal{L}_{\mathrm{pred}}$. 
% We remove each component individually while keeping the architecture and the number of expert branches fixed, ensuring that performance differences arise from the training objective rather than model capacity. 
% Specifically, all variants retain $K=3$ expert branches. We remove prior-based specialization by assigning $\tau=0$ to every expert, and disable each diversity regularizer by setting either $\lambda_{\mathrm{feat}}=0$ or $\lambda_{\mathrm{pred}}=0$.
As shown in Table~\ref{tab:diversity_ablation}, removing heterogeneous prior adjustments causes the largest decrease in overall accuracy, from 67.3\% to 58.7\%. It also yields a strongly head-biased performance profile, with 82.6\% accuracy on the Many group but only 37.3\% on the Few group. This result supports our design of using distinct prior adjustments to distribute expert strengths across the class-frequency spectrum. Removing either $\mathcal{L}_{\mathrm{feat}}$ or $\mathcal{L}_{\mathrm{pred}}$ also reduces overall and Medium-group accuracy, although Few-group performance remains comparable to that of the full objective. The full objective achieves the highest overall and Medium-group accuracy while maintaining strong performance on both Many and Few classes. These results support our claim that heterogeneous prior adjustments establish expert specialization, while feature and prediction diversity regularization further improve the usefulness of the resulting multi-expert supervision for distillation.

\paragraph{Number of Experts and Shared Depth Ablation}
We examine the sensitivity of our method to two architectural choices: the number of experts $K$ and the shared depth of the teacher. We vary $K\in\{2,\ldots,6 \}$ while fixing the shared depth to 1, and vary the shared depth from 0 to 3 while fixing $K=3$. A shared depth of 0 corresponds to fully independent experts, whereas larger values increase the portion of the backbone shared among experts.

As shown in Tab.~\ref{tab:architecture}, increasing $K$ from 2 to 3 improves the overall accuracy significantly from 66.0\% to 67.3\%. 
% While $K=4$ further improves it to 67.8\%, $K=5$ performs slightly worse than $K=4$, 
Further increasing $K$ may give slight improvements but show diminishing returns beyond $K=3$. In addition, $K=3$ shows the highest improvements in the Few-group, showing that 3 experts capture this much better. Considering this and the increased computational cost and complexity, we adopt $K=3$ as a robust accuracy--efficiency trade-off. We further find that through extensive ablation on other datasets, IF, IPC settings, $K=3$ shows performance gains over other $K$ values; we therefore use $K=3$ throughout as a practical trade-off. 

In Tab.~\ref{tab:architecture}, we show the depth at which the expert branches split. As mentioned in the Methodology section, when the split happens, the respective layers are duplicated and trained as separate experts. Prior to this, the rest of the architecture is shared. We find that at depth 1, the performance peaks, with other depths showing similar but lower performances. Hence, we set depth~$=1$ to be our default setting.

\begin{table}[t]
\centering
% \footnotesize
\setlength{\tabcolsep}{5pt}
\begin{tabular}{lcccc}
\toprule
Configuration & All & Many & Medium & Few \\
\midrule
\multicolumn{5}{l}{\emph{Number of experts $K$}} \\
\midrule
$K=2$ & $66.0$ & $57.7$ & $63.9$ & $77.2$ \\
$K=3$ & $67.3$ & $59.0$ & $\textbf{64.3}$ & $\textbf{79.5}$ \\
$K=4$ & $\textbf{67.8}$ & $62.7$ & $\textbf{64.3}$ & $77.6$ \\
$K=5$ & $67.6$ & $\textbf{64.0}$ & $63.2$ & $77.2$ \\
$K=6$ & $67.1$ & $62.8$ & $64.1$ & $75.4$ \\

\midrule
\multicolumn{5}{l}{\emph{Shared depth}} \\
\midrule
$0$ & $66.6$ & $58.8$ & $63.0$ & $79.3$ \\
$1$ & $\textbf{67.3}$ & $\textbf{59.0}$ & $\textbf{64.3}$ & $\textbf{79.5}$ \\
$2$ & $66.3$ & $58.2$ & $63.2$ & $78.6$ \\
$3$ & $66.5$ & $58.0$ & $63.7$ & $78.8$ \\
\bottomrule
\end{tabular}

\caption{Effect of the number of experts $K$ and the branching (shared)
depth on CIFAR-10-LT ($\mathrm{IF}=50$, $\mathrm{IPC}=10$). Based on the ablation results, we set $K=3$ and the shared depth 1 in experiments. The best results are shown in bold.}
\label{tab:architecture}

\end{table}

% \begin{figure}[t]
%     \centering
%     \includegraphics[width=\linewidth]{Figures/ablation_final_2.pdf}
%     \small
%     \caption{(a) Effect of the number of experts $K$ and (b) the branching shared depth on CIFAR-10-LT ($\mathrm{IF}=50$, $\mathrm{IPC}=10$). Based on the ablation results, we set K=3 and the shared depth 1 in experiments.
%     }
%     \label{fig:fig4}
% \end{figure}

% \begin{table}[t]
% \centering
% \footnotesize
% \setlength{\tabcolsep}{5pt}
% \begin{tabular}{lcccc}
% \toprule
% Supervising expert & All & Many & Medium & Few \\
% \midrule
% Expert 1 ($\tau_1$) & $56.2$ & $\textbf{82.7}$ & $55.4$ & $30.7$ \\
% Expert 2 ($\tau_2$) & $\underline{63.0}$ & $47.7$ & $\underline{63.7}$ & $\underline{77.3}$ \\
% Expert 3 ($\tau_3$) & $25.0$ & $0.1$ & $14.0$ & $64.6$ \\
% \textbf{Ensemble (ours)} & $\textbf{67.3}$ & $59.0$ & $\textbf{64.3}$ & $\textbf{79.5}$ \\
% \bottomrule
% \end{tabular}
% \caption{Per-expert distillation on CIFAR-10-LT ($\mathrm{IF}=50$, $\mathrm{IPC}=10$). Each row uses a single expert to supervise both Recover and Relabel; the last row is our full ensemble.}
% \label{tab:specialization}
% \end{table}
\begin{table}[t]
\centering
\footnotesize
\setlength{\tabcolsep}{5pt} % 필요시 주석 처리하거나 숫자를 조절하세요
\begin{tabular}{lcccc}
\toprule
Supervising expert & All & Many & Medium & Few \\
\midrule
Expert 1 ($\tau_1$) & $56.2$ & $\textbf{82.7}$ & $55.4$ & $30.7$ \\
Expert 2 ($\tau_2$) & $\underline{63.0}$ & $47.7$ & $\underline{63.7}$ & $\underline{77.3}$ \\
Expert 3 ($\tau_3$) & $25.0$ & $0.1$ & $14.0$ & $64.6$ \\
\textbf{Ensemble (ours)} & $\textbf{67.3}$ & $59.0$ & $\textbf{64.3}$ & $\textbf{79.5}$ \\
\bottomrule
\end{tabular}
\caption{Ablation study on expert specialization on CIFAR-10-LT ($\mathrm{IF}=50$, $\mathrm{IPC}=10$). Each row uses a single expert with a different $\tau_k$ value to supervise both Recover and Relabel, while the final row reports the performance of our full ensemble. The best and second-best results are highlighted in bold and underlined, respectively.}
\label{tab:specialization}
\end{table}

\paragraph{Expert Specialization Analysis}
To verify that the distinct prior adjustments induce experts with different strengths, $\tau_k$, across the class-frequency spectrum. Each expert is first trained, then utilized independently only for Recover and Relabel without the other experts. This setting isolates the information learned and transferred by each expert to the distilled dataset. As shown in Table~\ref{tab:specialization}, Expert 1, trained with the weakest prior adjustment $\tau_1$, achieves the highest Many-group accuracy of 82.7\% but performs poorly on the Few group. Expert 2 ($\tau_2$) provides a more balanced supervision signal, achieving the highest overall accuracy among the individual experts and strong performance on the Medium and Few groups. Expert 3 ($\tau_3$), trained with the strongest prior adjustment, shifts further toward rare classes, obtaining 64.6\% on the Few group while showing limited performance on the Many and Medium groups. These results show that increasing the prior-adjustment strength progressively shifts expert specialization from frequent to underrepresented classes. Combining the experts achieves the best All, Medium-group, and Few-group accuracy while retaining reasonable Many-group performance. This supports our design hypothesis that heterogeneous prior adjustments produce frequency-aligned expert specialization and that aggregating their complementary knowledge provides more balanced supervision for LTDD.

\begin{table}[t]
\centering
\small
\setlength{\tabcolsep}{2pt}
\begin{tabular}{c|ccc}
\toprule
Method & ConvNet-3 & VGG-11 & ResNet-18 \\
\midrule
RDED  & 41.2 & 41.6 & 37.5 \\
DAMED & 53.4 & 29.7 & 43.6 \\
RLDD  & 62.7 & 64.6 & 58.7 \\
Ours  & \textbf{65.9} & \textbf{65.7} & \textbf{67.0} \\
\bottomrule
\end{tabular}
\caption{Cross-architecture evaluation on CIFAR-10-LT ($\mathrm{IF}=100$,
$\mathrm{IPC}=10$). The best results are shown in bold.}
\label{tab:cross_arch}
\end{table}

\paragraph{Cross-Architecture Performance}
To evaluate cross-architecture generalization, we train three student models, ConvNet-3, VGG-11~\cite{simonyan2015very}, and ResNet-18~\cite{he2016deep}, on the distilled dataset produced from our method. We utilize CIFAR-10-LT (IF=100, IPC=10) to compare to official scores from previously reported works~\cite{zhao2025distilling, cui2026rethinking}. 
As shown in Table~\ref{tab:cross_arch}, our method consistently achieves the best performance across all three student architectures. While the baseline methods exhibit substantial performance variation depending on the student architecture, our method maintains consistently high accuracy, ranging from 65.7\% to 67.0\%. These results indicate that our proposed method generalizes well to different student architectures. 
% preserves transferable supervision that generalizes well across different student architectures.

\section{Conclusion}

In this paper, we explore the head--tail trade-off in long-tailed dataset distillation and introduce a partially shared multi-expert teacher \textbf{LTD3}. Distinct prior adjustments and diversity objectives specialize the experts across the class-frequency spectrum, while multi-expert statistics and aggregated logits supervise image recovery and soft relabeling. Experiments across multiple benchmarks, IF, and IPC settings show consistent improvements over strong baselines.
Our results suggest that effective LTDD requires combining multiple supervisory perspectives rather than relying on a single debiased teacher. Future work could investigate adaptive expert selection and aggregation, and extend the proposed framework to tasks beyond image classification.

\section*{Acknowledgments}
This work was supported by the Institute of Information \& Communications Technology Planning \& Evaluation (IITP) grant funded by the Korean government (MSIT) under Grant RS-2025-02263977 (Development of Communication Platform supporting User Anonymization and Finger Spelling-Based Input Interface for Protecting the Privacy of Deaf Individuals) and by the National Research Foundation of Korea(NRF) grant funded by the Korean government(MSIT)(No. RS-2026-25476101).
% This work is supported by.

\bibliography{aaai2027}

\begin{thebibliography}{38}
\providecommand{\natexlab}[1]{#1}

\bibitem[{Aimar et~al.(2023)Aimar, Jonnarth, Felsberg, and Kuhlmann}]{aimar2023balanced}
Aimar, E.~S.; Jonnarth, A.; Felsberg, M.; and Kuhlmann, M. 2023.
\newblock Balanced product of calibrated experts for long-tailed recognition.
\newblock In \emph{Proceedings of the IEEE/CVF conference on computer vision and pattern recognition}, 19967--19977.

\bibitem[{Baek et~al.(2026)Baek, Lee, Lee, and Cho}]{baek2026stay}
Baek, S.~H.; Lee, J.; Lee, H.; and Cho, J.~W. 2026.
\newblock Stay in your Lane: Role Specific Queries with Overlap Suppression Loss for Dense Video Captioning.
\newblock In \emph{Proceedings of the IEEE/CVF Conference on Computer Vision and Pattern Recognition (CVPR)}.
\newblock ArXiv:2603.11439.

\bibitem[{Cazenavette et~al.(2022)Cazenavette, Wang, Torralba, Efros, and Zhu}]{cazenavette2022dataset}
Cazenavette, G.; Wang, T.; Torralba, A.; Efros, A.~A.; and Zhu, J.-Y. 2022.
\newblock Dataset Distillation by Matching Training Trajectories.
\newblock In \emph{Proceedings of the IEEE/CVF Conference on Computer Vision and Pattern Recognition}, 4750--4759.

\bibitem[{Cazenavette et~al.(2023)Cazenavette, Wang, Torralba, Efros, and Zhu}]{cazenavette2023generalizing}
Cazenavette, G.; Wang, T.; Torralba, A.; Efros, A.~A.; and Zhu, J.-Y. 2023.
\newblock Generalizing dataset distillation via deep generative prior.
\newblock In \emph{Proceedings of the IEEE/CVF conference on computer vision and pattern recognition}, 3739--3748.

\bibitem[{Chu et~al.(2020)Chu, Bian, Liu, and Ling}]{chu2020feature}
Chu, P.; Bian, X.; Liu, S.; and Ling, H. 2020.
\newblock Feature space augmentation for long-tailed data.
\newblock In \emph{European conference on computer vision}, 694--710. Springer.

\bibitem[{Cui et~al.(2026)Cui, Qin, Li, Zhou, Li, and Li}]{cui2026rethinking}
Cui, X.; Qin, Y.; Li, X.; Zhou, W.; Li, H.; and Li, H. 2026.
\newblock Rethinking long-tailed dataset distillation: A uni-level framework with unbiased recovery and relabeling.
\newblock In \emph{Proceedings of the AAAI Conference on Artificial Intelligence}, volume~40, 3443--3451.

\bibitem[{Cui et~al.(2019)Cui, Jia, Lin, Song, and Belongie}]{cui2019class}
Cui, Y.; Jia, M.; Lin, T.-Y.; Song, Y.; and Belongie, S. 2019.
\newblock Class-balanced loss based on effective number of samples.
\newblock In \emph{Proceedings of the IEEE/CVF conference on computer vision and pattern recognition}, 9268--9277.

\bibitem[{Deng et~al.(2009)Deng, Dong, Socher, Li, Li, and Fei-Fei}]{deng2009imagenet}
Deng, J.; Dong, W.; Socher, R.; Li, L.-J.; Li, K.; and Fei-Fei, L. 2009.
\newblock Imagenet: A large-scale hierarchical image database.
\newblock In \emph{2009 IEEE conference on computer vision and pattern recognition}, 248--255. Ieee.

\bibitem[{Dong et~al.(2026)Dong, Zhao, Yu, Wu, and Wang}]{dong2026guide}
Dong, Y.; Zhao, Z.; Yu, L.; Wu, D.; and Wang, P. 2026.
\newblock {GUIDE}: Gated Uncertainty-Informed Disentangled Experts for Long-tailed Recognition.
\newblock In \emph{The Fourteenth International Conference on Learning Representations}.

\bibitem[{Gu et~al.(2024)Gu, Vahidian, Kungurtsev, Wang, Jiang, You, and Chen}]{gu2024efficient}
Gu, J.; Vahidian, S.; Kungurtsev, V.; Wang, H.; Jiang, W.; You, Y.; and Chen, Y. 2024.
\newblock Efficient dataset distillation via minimax diffusion.
\newblock In \emph{Proceedings of the IEEE/CVF Conference on Computer Vision and Pattern Recognition}, 15793--15803.

\bibitem[{He et~al.(2016)He, Zhang, Ren, and Sun}]{he2016deep}
He, K.; Zhang, X.; Ren, S.; and Sun, J. 2016.
\newblock Deep residual learning for image recognition.
\newblock In \emph{Proceedings of the IEEE conference on computer vision and pattern recognition}, 770--778.

\bibitem[{Jiang et~al.(2025)Jiang, Zhao, Zhang, Li, Shan, Wu, and Su}]{jiang2025rectifying}
Jiang, C.; Zhao, H.; Zhang, X.; Li, Z.; Shan, Q.; Wu, S.; and Su, J. 2025.
\newblock Rectifying Soft-Label Entangled Bias in Long-Tailed Dataset Distillation.
\newblock In \emph{Advances in Neural Information Processing Systems}, volume~38.

\bibitem[{Kang et~al.(2019)Kang, Xie, Rohrbach, Yan, Gordo, Feng, and Kalantidis}]{kang2019decoupling}
Kang, B.; Xie, S.; Rohrbach, M.; Yan, Z.; Gordo, A.; Feng, J.; and Kalantidis, Y. 2019.
\newblock Decoupling representation and classifier for long-tailed recognition.
\newblock \emph{arXiv preprint arXiv:1910.09217}.

\bibitem[{Kim, Jeong, and Shin(2020)}]{kim2020m2m}
Kim, J.; Jeong, J.; and Shin, J. 2020.
\newblock M2m: Imbalanced classification via major-to-minor translation.
\newblock In \emph{Proceedings of the IEEE/CVF conference on computer vision and pattern recognition}, 13896--13905.

\bibitem[{LeCun et~al.(1998)LeCun, Bottou, Bengio, Haffner et~al.}]{lecun1998gradient}
LeCun, Y.; Bottou, L.; Bengio, Y.; Haffner, P.; et~al. 1998.
\newblock Gradient-based learning applied to document recognition.
\newblock \emph{Proceedings of the IEEE}, 86(11): 2278--2324.

\bibitem[{Lee et~al.(2022)Lee, Chun, Jung, Yun, and Yoon}]{lee2022dataset}
Lee, S.; Chun, S.; Jung, S.; Yun, S.; and Yoon, S. 2022.
\newblock Dataset condensation with contrastive signals.
\newblock In \emph{International Conference on Machine Learning}, 12352--12364. PMLR.

\bibitem[{Lei and Tao(2023)}]{lei2023comprehensive}
Lei, S.; and Tao, D. 2023.
\newblock A comprehensive survey of dataset distillation.
\newblock \emph{IEEE Transactions on Pattern Analysis and Machine Intelligence}, 46(1): 17--32.

\bibitem[{Liu and Du(2025)}]{liu2025evolution}
Liu, P.; and Du, J. 2025.
\newblock The evolution of dataset distillation: Toward scalable and generalizable solutions.
\newblock \emph{arXiv preprint arXiv:2502.05673}.

\bibitem[{Liu et~al.(2019)Liu, Miao, Zhan, Wang, Gong, and Yu}]{liu2019largeimagenetlt}
Liu, Z.; Miao, Z.; Zhan, X.; Wang, J.; Gong, B.; and Yu, S.~X. 2019.
\newblock Large-scale long-tailed recognition in an open world.
\newblock In \emph{CVPR}.

\bibitem[{Menon et~al.(2021)Menon, Jayasumana, Rawat, Jain, Veit, and Kumar}]{menon2021longtail}
Menon, A.~K.; Jayasumana, S.; Rawat, A.~S.; Jain, H.; Veit, A.; and Kumar, S. 2021.
\newblock Long-tail learning via logit adjustment.
\newblock In \emph{International Conference on Learning Representations}.

\bibitem[{Paul, Ganguli, and Dziugaite(2021)}]{paul2021deep}
Paul, M.; Ganguli, S.; and Dziugaite, G.~K. 2021.
\newblock Deep learning on a data diet: Finding important examples early in training.
\newblock \emph{Advances in neural information processing systems}, 34: 20596--20607.

\bibitem[{Ren et~al.(2020)Ren, Yu, Ma, Zhao, Yi et~al.}]{ren2020balanced}
Ren, J.; Yu, C.; Ma, X.; Zhao, H.; Yi, S.; et~al. 2020.
\newblock Balanced meta-softmax for long-tailed visual recognition.
\newblock \emph{Advances in neural information processing systems}, 33: 4175--4186.

\bibitem[{Sener and Savarese(2017)}]{sener2017active}
Sener, O.; and Savarese, S. 2017.
\newblock Active learning for convolutional neural networks: A core-set approach.
\newblock \emph{arXiv preprint arXiv:1708.00489}.

\bibitem[{Shao et~al.(2024)Shao, Zhou, Chen, and Shen}]{shao2024elucidating}
Shao, S.; Zhou, Z.; Chen, H.; and Shen, Z. 2024.
\newblock Elucidating the Design Space of Dataset Condensation.
\newblock In \emph{Advances in Neural Information Processing Systems}, volume~37.

\bibitem[{Shi et~al.(2023)Shi, Wei, Xiang, and Li}]{shi2023re}
Shi, J.-X.; Wei, T.; Xiang, Y.; and Li, Y.-F. 2023.
\newblock How re-sampling helps for long-tail learning?
\newblock \emph{Advances in Neural Information Processing Systems}, 36: 75669--75687.

\bibitem[{Simonyan and Zisserman(2015)}]{simonyan2015very}
Simonyan, K.; and Zisserman, A. 2015.
\newblock Very deep convolutional networks for large-scale image recognition.
\newblock In \emph{3rd international conference on learning representations (ICLR 2015)}. Computational and Biological Learning Society.

\bibitem[{Sun et~al.(2017)Sun, Shrivastava, Singh, and Gupta}]{sun2017revisiting}
Sun, C.; Shrivastava, A.; Singh, S.; and Gupta, A. 2017.
\newblock Revisiting unreasonable effectiveness of data in deep learning era.
\newblock In \emph{Proceedings of the IEEE international conference on computer vision}, 843--852.

\bibitem[{Sun et~al.(2024)Sun, Shi, Yu, and Lin}]{sun2024diversity}
Sun, P.; Shi, B.; Yu, D.; and Lin, T. 2024.
\newblock On the Diversity and Realism of Distilled Dataset: An Efficient Dataset Distillation Paradigm.
\newblock In \emph{Proceedings of the IEEE/CVF Conference on Computer Vision and Pattern Recognition}, 9390--9399.

\bibitem[{Wang et~al.(2018)Wang, Zhu, Torralba, and Efros}]{wang2018dataset}
Wang, T.; Zhu, J.-Y.; Torralba, A.; and Efros, A.~A. 2018.
\newblock Dataset distillation.
\newblock \emph{arXiv preprint arXiv:1811.10959}.

\bibitem[{Wang et~al.(2021)Wang, Lian, Miao, Liu, and Yu}]{wang2021longtailed}
Wang, X.; Lian, L.; Miao, Z.; Liu, Z.; and Yu, S. 2021.
\newblock Long-tailed Recognition by Routing Diverse Distribution-Aware Experts.
\newblock In \emph{International Conference on Learning Representations}.

\bibitem[{Yin, Xing, and Shen(2023)}]{yin2023squeeze}
Yin, Z.; Xing, E.; and Shen, Z. 2023.
\newblock Squeeze, Recover and Relabel: Dataset Condensation at {ImageNet} Scale from a New Perspective.
\newblock \emph{arXiv preprint arXiv:2306.13092}.

\bibitem[{Yu, Liu, and Wang(2023)}]{yu2023dataset}
Yu, R.; Liu, S.; and Wang, X. 2023.
\newblock Dataset distillation: A comprehensive review.
\newblock \emph{IEEE transactions on pattern analysis and machine intelligence}, 46(1): 150--170.

\bibitem[{Zhang et~al.(2023)Zhang, Kang, Hooi, Yan, and Feng}]{zhang2023deep}
Zhang, Y.; Kang, B.; Hooi, B.; Yan, S.; and Feng, J. 2023.
\newblock Deep long-tailed learning: A survey.
\newblock \emph{IEEE transactions on pattern analysis and machine intelligence}, 45(9): 10795--10816.

\bibitem[{Zhao and Bilen(2023)}]{zhao2023dataset}
Zhao, B.; and Bilen, H. 2023.
\newblock Dataset Condensation with Distribution Matching.
\newblock In \emph{Proceedings of the IEEE/CVF Winter Conference on Applications of Computer Vision}, 6514--6523.

\bibitem[{Zhao, Mopuri, and Bilen(2021)}]{zhao2021dataset}
Zhao, B.; Mopuri, K.~R.; and Bilen, H. 2021.
\newblock Dataset Condensation with Gradient Matching.
\newblock In \emph{International Conference on Learning Representations}.

\bibitem[{Zhao et~al.(2023)Zhao, Li, Qin, and Yu}]{zhao2023improved}
Zhao, G.; Li, G.; Qin, Y.; and Yu, Y. 2023.
\newblock Improved distribution matching for dataset condensation.
\newblock In \emph{Proceedings of the IEEE/CVF conference on computer vision and pattern recognition}, 7856--7865.

\bibitem[{Zhao et~al.(2025)Zhao, Wang, Shang, Wang, and Yan}]{zhao2025distilling}
Zhao, Z.; Wang, H.; Shang, Y.; Wang, K.; and Yan, Y. 2025.
\newblock Distilling Long-tailed Datasets.
\newblock In \emph{Proceedings of the IEEE/CVF Conference on Computer Vision and Pattern Recognition}, 30609--30618.

\bibitem[{Zhou et~al.(2020)Zhou, Cui, Wei, and Chen}]{zhou2020bbn}
Zhou, B.; Cui, Q.; Wei, X.-S.; and Chen, Z.-M. 2020.
\newblock Bbn: Bilateral-branch network with cumulative learning for long-tailed visual recognition.
\newblock In \emph{Proceedings of the IEEE/CVF conference on computer vision and pattern recognition}, 9719--9728.

\end{thebibliography}


\iffalse 
\appendix

\twocolumn[
{\centering
{\LARGE\bfseries Appendix\par}
\smallskip
\smallskip
{\LARGE\bfseries LTD3: Long-Tailed Dataset Distillation with Diverse Experts\par}
\bigskip
}
]
\renewcommand{\thetable}{\Alph{table}}
\renewcommand{\thefigure}{\Alph{figure}}
\renewcommand{\thealgorithm}{\Alph{algorithm}}
\setcounter{table}{0}
\setcounter{figure}{0}
\setcounter{algorithm}{0}

\input{sec/appendix}
\fi
\end{document}